\documentclass[lettersize,journal]{IEEEtran}
\usepackage{amsmath,amsfonts}
\usepackage{amssymb}
\usepackage{tabularx}
\usepackage{tabu}
\usepackage{amsthm}
\usepackage{algorithm}
\usepackage{algpseudocode}

\usepackage{makecell}  % Provides \Xhline{...} and \Xcline{...}{...}
\usepackage{array}     % Provides custom column specifiers like !{\vrule width ...}
\usepackage{multirow}  % Provides \multirow
\usepackage[caption=false,font=normalsize,labelfont=sf,textfont=sf]{subfig}
\usepackage{textcomp}
\usepackage{stfloats}
\usepackage{url}
\usepackage{verbatim}
\usepackage{graphicx}
\usepackage{multicol}
\usepackage{array}    % For fixed column widths (optional)

\usepackage{cite}
\usepackage[hidelinks]{hyperref}

\usepackage{balance}

\usepackage[T1]{fontenc}
\usepackage[utf8]{inputenc}

\usepackage{booktabs} % For better table formatting
\usepackage[table]{xcolor}
\usepackage{threeparttable}
\usepackage{comment} % comment out blocks
\usepackage{enumitem}

\usepackage{soul} %For highlighting text

\newtheoremstyle{italictheorem}% 〈name〉
{3pt}   % Space above
{3pt}   % Space below
{\itshape} % Body font
{} % Indent amount
{\bfseries} % Head font
{.} % Punctuation after theorem head
{ } % Space after theorem head
{\thmname{#1}\thmnumber{~#2}\thmnote{ [#3]}} % Head spec — this enables the [short name]

\theoremstyle{italictheorem}
\newtheorem{definition}{Definition}

\newtheorem{theorem}{Theorem}

\newtheorem{assumption}{Assumption}
\newtheorem{corollary}{Corollary}

\newcounter{conditionctr}[proposition]  % reset with each proposition
\renewcommand{\theconditionctr}{Condition~\arabic{conditionctr}}

\DeclareSymbolFont{boldoperators}{OT1}{cmr}{bx}{n}
\SetSymbolFont{boldoperators}{bold}{OT1}{cmr}{bx}{n}
\edef\bar{\unexpanded{\protect\mathaccentV{bar}}\number\symboldoperators16}

\begin{document}

\title{ Securing the Winning Ticket: Neural Network Architecture Learning}

\author{Mohammad Amin Omidi, Babak Seyfe,\thanks{M. A. Omidi and B. Seyfe (corresponding author) are with the Information Theoretic Learning Systems Laboratory (ITLSL), Department of Electrical Engineering, Shahed University,
		Tehran, Iran, E-mails: \{m-omidi, seyfe\}@shahed.ac.ir}
	and Shahrokh Valaee, \IEEEmembership{Fellow, IEEE}
	\thanks{S. Valaee is with the Department of Electrical and Computer Engineering, University of Toronto, Toronto, Canada, E-mail: valaee@ece.utoronto.ca}}

%\markboth{IEEE Transactions on Neural Networks and Learning Systems, December 2026}%


\maketitle

\begin{abstract}
The substantial computational complexity of Deep Neural Networks \textbf{(DNN)} remains a fundamental challenge. A major source of this complexity arises from the need to compute and update an extremely large number of parameters during training. The \textit{Strong Lottery Ticket Hypothesis} \textbf{(SLTH)} has been proposed, suggesting that within sufficiently large networks, \textit{there exists} a randomly initialized sparse sub-network that can achieve performance comparable to the full model.
This paper proposes a novel method, Layerwise wInning Ticket Estimator (LITE), to identify a sparse sub-network that delivers optimal performance with minimal computational cost among winning tickets.  

Using  this learning approach that adapts the architecture of deep neural networks during training by incrementally\textit{ adding a few nodes} and \textit{pruning redundant ones}, LITE attains performance comparable to conventionally trained networks while maintaining a compact structure. 
This approach eliminates the need for parameter updates and backpropagation entirely; all network parameters, except those in the output layer, are assigned randomly. 
Moreover, by employing \textit{Probably Approximately Correct} (PAC) bounds, we provide theoretical guarantees that the method identifies a low‑complexity, high‑performance subnetwork with high probability. Consequently, our framework yields the most parsimonious model subnetwork that relies solely on these randomly chosen parameters.

Our code demo is available at: \url{https://github.com/OmidiAmin/LITE}.

\end{abstract}


\section{Introduction}\label{sec:intro}
\IEEEPARstart{D}{eep} Neural Networks (DNNs) represent state-of-the-art methods for feature extraction and classification\cite{goodfellow2016deep,howard2017mobilenets,sandler2018mobilenetv2,howard2019searching}. Given access to a sufficiently large training dataset, a high‑dimensional parametric deep neural network is capable of automatically learning discriminative feature representations from raw inputs and, based on these learned features, producing highly accurate label predictions\cite{goodfellow2016deep,roberts2022PDLT}. 

Despite their strong capability for automatic feature extraction, DNNs typically require substantial memory and computational resources during training, which limits their deployment on platforms with limited computational power such as edge devices\cite{han2016deepcompression,sze2017efficient}.
One approach to reduce the computational complexity of DNNs is to apply accuracy-preserving pruning to a large deep neural network\cite{han2016deepcompression, Molchanov2016PruningCN,luo2017thinet,liu2017learning,Lee2019SNIPSN,Wang2020Picking,frankle2019lottery}.

The conventional pruning paradigm involves fully training the deep neural network and subsequently eliminating nodes or connections that exhibit minimal influence on the network accuracy \cite{lecun1989optimal,hassibi1993optimal,han2015learning}.  Nevertheless, given that the training of large DNNs is already computationally and memory intensive, post training pruning approaches may still entail considerable temporal and resource expenditures
 \cite{han2016deepcompression,liu2017learning}.

An empirical observation \cite{frankle2019lottery} has questioned the need to pretrain deep neural networks in order to uncover a small sub-network with strong predictive performance. Through random pruning of a substantial fraction of connections, the authors revealed that sparse sub-networks (initialized with the same random weights as the original DNN) are capable of rivaling the fully trained original network in performance.
 The sub-networks satisfying this property are referred to as \emph{winning tickets}, and the hypothesis that such winning tickets exist is known as the \emph{Lottery Ticket Hypothesis} (LTH).

Further examinations of randomly initialized DNNs have revealed unexpected results. In \cite{ramanujan2020s}, the authors fixed the randomly initialized weights of a DNN and kept them untrainable. Instead, they trained a scoring function over these fixed random weights to estimate the importance of the network connections. They then removed a large portion of the connections with the lowest scores and observed that, without any further weight training, the resulting pruned sub-network achieved performance substantially better than random guessing. Moreover, by increasing the width of the original randomly initialized DNN, the pruned network could achieve performance approaching state-of-the-art levels without any weight training. 

The authors of \cite{malach2020proving} referred to the phenomenon observed in \cite{ramanujan2020s} as the \emph{Strong Lottery Ticket Hypothesis} (SLTH) and proved that, for sufficiently wide and deep \emph{Fully Connected Networks} (FCNs), winning tickets satisfying the SLTH exist.

\vspace{\baselineskip}
\noindent\textbf{Recent Studies} 
%\cite{otsuka2026strong,kumar2026unified,kolle2025investigating,altmann2024finding,liu2024survey}

The study in \cite{christopherson2026double} extends the winning-ticket identification approach of \cite{ramanujan2020s} by replacing layer-wise network sparsity optimization with unified sparsity optimization over the entire network. However, their algorithm still relies on gradient-based optimization of the sparsity mask, resulting in training times comparable to those of conventional DNNs. Moreover, they evaluate their method only on \emph{Fully Connected Networks} (FCNs), which generally perform worse than \emph{Convolutional Neural Networks} (CNNs) on image classification tasks. Furthermore, they treat the overall network sparsity level as a hyperparameter (e.g., setting it to 90\%), although there is no guarantee that a specific sparsity level will recover the winning ticket.

The authors of \cite{altmann2024finding} attempted to identify the SLTH by applying a genetic algorithm to a large randomly weighted DNN. At each stage of their algorithm, they remove weight connections from the original DNN such that the empirical risk of the resulting pruned sub-network remains close to that of the fully trained original DNN. Although they claim that backpropagation is not used during the pruning process, their method requires the loss value of the full network to run the algorithm. Therefore, the original full DNN must first be trained, which eliminates any computational complexity benefit during the training phase. Moreover, repeatedly evaluating the loss function for every network update within the genetic algorithm incurs a substantial computational cost and significantly increases execution time. In addition, the method is assessed only on synthetically generated datasets, with no evaluation conducted on real-world public benchmarks. Finally, the authors present neither theoretical nor empirical evidence demonstrating that their pruning strategy can identify a near-optimal winning ticket.

In \cite{schonberger2026towards}, a genetic algorithm is employed to identify winning tickets within the SLTH framework. However, the search procedure is heuristic in nature, and it remains unclear whether it converges asymptotically to an optimal solution. Moreover, the approach incurs substantially higher computational costs than conventional DNN training based on SGD and backpropagation. Finally, the authors do not provide any theoretical analysis to support the effectiveness or convergence properties of their method.

To identify winning tickets in the LTH framework, the authors of \cite{stefanski2026routing} first cluster the input data and then determine a separate winning ticket for each cluster. These winning tickets are subsequently combined in a \textit{Mixture of Experts}  \cite{shazeer2017outrageously} and jointly optimized for classification. As the training process requires simultaneous updates of both network parameters and masks, the method is computationally demanding.

The authors of \cite{hiroaki2026memory} extend the work of \cite{ramanujan2020s} to quantify the label uncertainty of winning tickets. They apply dropout to the obtained winning tickets and use Bayesian optimization to measure the confidence of their predictions. Their method still relies on backpropagation through the entire network.

In \cite{kummer2025weisfeiler} the existence of winning tickets for the SLTH in \emph{Graph Neural Networks} (GNNs) is proved. The study in \cite{kummer2026unifying} further extends these results by proving the existence of winning tickets for \emph{Relational GNNs} (RGNNs) and \emph{Temporal GNNs} (TGNNs).

The authors of \cite{kolle2025investigating} investigated the LTH and SLTH for \emph{Variational Quantum Circuits} (VQCs), which are analogous to classical neural networks in the field of \emph{Quantum Computing} (QC). It has been observed that, for VQCs with a large number of parameters, the parameter optimization landscape becomes flat, causing traditional training based on weight updates using gradient descent to fail \cite{larocca2025barren}. This phenomenon is known as the \emph{Barren Plateau} (BP) phenomenon \cite{larocca2025barren}. The authors of \cite{kolle2025investigating} claim that utilizing the SLTH can bypass this detrimental phenomenon. However, they use a genetic algorithm to identify the SLTH, without providing any theoretical guarantee of the optimality of this approach. Moreover, their experimental evaluation is limited to the relatively simple Iris dataset \cite{fisher1936multiple}.

In \cite{kumar2026unified} analytical studies are done on the SLTH by formulating it as a \emph{Random Subset Sum Problem} (RSSP) and obtaines theoretical guarantees for the existence of winning tickets when the weights of the DNN are sampled from a discrete distribution.

The authors of \cite{otsuka2026strong} proved the existence of winning tickets for the SLTH in transformer networks with \emph{Multiple Attention Heads} (MAHs).
For a thorough and detailed review of the LTH and SLTH, see \cite{liu2024survey}.

The LTH literature survey in \cite{martinelli2026puzzling} explains that the observation that training winning tickets in isolation improves as the network width increases is attributed to the creation of escape dimensions that help avoid being trapped in poor local minima, rather than to the combinatorial increase in the number of winning tickets, which has not been theoretically established.

Despite the demonstrated feasibility of finding such winning tickets, an efficient pruning method that offers a computational advantage over conventional DNN training has yet to be developed. For example, in \cite{ramanujan2020s}, the network weights are fixed at their random initialization, while a separate set of score parameters is trained to determine which connections should be retained. Consequently, the computational complexity of this approach during training remains comparable to that of conventional DNN training, and thus it does not provide a significant reduction in training computational complexity.

As a result, several challenging questions arise: 
\begin{itemize}
\item What is the ultimate limit of pruning redundant nodes or connections in a DNN while preserving the highest possible predictive performance among all possible sub-networks?

\item Is it feasible to discover the most parsimonious sub-networks, requiring far less computation than applying stochastic gradient descent and backpropagation to the full network, without incurring any significant degradation in performance?

\item Can a theoretically grounded and broadly applicable approach be established for identifying winning-ticket sub-networks in randomly initialised deep neural networks?
\end{itemize}

In this paper, in response to the above questions, we propose a novel method for identifying the most parsimonious winning ticket satisfying the SLTH. 
This method performs layer-wise architectural updates. Specifically, after pruning a layer, a number of neurons are added to the subsequent layer to enhance its representational capacity, and the entire augmented layer is then pruned to retain only the most relevant neurons. In other words, the network architecture evolves during training, with its structure being continuously refined based on information extracted from the data.
Moreover, at each layer, our pruning algorithm does not require backpropagation through the entire network; instead, its computational complexity is on the order of that of linear classification.

We also demonstrate that our proposed method, the \emph{Layerwise wInning Ticket Estimator} (LITE), achieves accuracy comparable to that of conventionally trained networks in most cases while maintaining substantially lower computational complexity.
We establish that, with high probability, the LITE method recovers the most parsimonious winning ticket while preserving the maximum achievable predictive accuracy.

In summary, the main contributions of this paper are as follows
\begin{itemize}
	\item We propose \emph{Layerwise wInning Ticket Estimator} (LITE) for efficiently identifying the most parsimonious and accurate sub-network (winning ticket) within a randomly weighted DNN.
	\item We prove that, with high probability, LITE identifies the most parsimonious and accurate sub-network given a sufficiently large amount of input data.
	\item Our experimental results on diverse, publicly available datasets demonstrate that LITE achieves state‑of‑the‑art predictive performance while substantially reducing both training and inference times; all without relying on backpropagation for learning.
	  
\end{itemize}

This manuscript is organized as follows. Section \ref{sec:gen form} introduces the basic formulations related to DNN training. Section \ref{sec:node pruning} introduces the general framework for node-feature compression in DNNs and, based on this framework, presents the LITE algorithm. Section \ref{sec:theory} presents the theoretical analysis of the LITE algorithm. Section \ref{sec:lite} presents an appropriate instantiation of the node-compression function. Section \ref{sec:exp results} presents the experimental results. Finally, Section \ref{sec:conclusion} concludes the manuscript.

\subsection{Notation}
We represent scalar values by lowercase letters (e.g. $a$), vectors by bold lowercase letters (e.g. $\boldsymbol{x}$), and matrices by bold uppercase letters (e.g. $\boldsymbol{X}$). We denote $[J] = \{1, 2, \dots, J\}$, where $J$ is a positive integer. 
Given a vector $\boldsymbol{x}\in\mathbb{R}^d$ and a set $\mathcal{S}\subseteq[d]$, the operation $[\boldsymbol{x}]_{\mathcal{S}}$ produces a new vector by retaining the elements of $\boldsymbol{x}$ whose indices belong to $\mathcal{S}$, with the retained elements arranged in increasing order of their indices. 
By $\text{card}(\mathcal{S})$, we denote the cardinality of the set $\mathcal{S}$.
By $\text{supp}(\boldsymbol{x})$, we denote the index set of the nonzero elements of the vector $\boldsymbol{x}$.
The symbol $\mathbb{R}^+$ denotes the set of non-negative real numbers. We denote $\odot$ as the Hadamard product.
We show the real-valued sequence $\{a_n\}_{n=1}^{\infty}$ is of the order $o(1)$ if $\lim_{n\rightarrow \infty} a_n = 0$ holds\footnote{See chapter 3 of \cite{cormen2022introduction} for more details.}.

\section{General Formulation of Deep Neural Networks}\label{sec:gen form}
In this section, we provide the basic formulations of two popular deep neural network architectures: \emph{Fully Connected Networks} (FCNs), and \emph{Convolutional Neural Networks} (CNNs). We study these architectures for the multi-class classification task. First, we review some basic definitions.

%\subsection{Basic Definitions and Formulations}
Let $\boldsymbol{x}^{(0)} \in \mathcal{X}_0$, where $\mathcal{X}_0 \subseteq \mathbb{R}^{d_0}$, denote a $d_0$-dimensional input vector\footnote{Since each layer of a DNN operates on a transformed input vector, we use a unified notation for the input to each layer. Specifically, the input to the $l$-th layer, $l\in [L]$ is indexed by $m = l-1$. Consequently, the input to the first layer (i.e. $l=1$) is indexed by $0$.} and let $y \in [J]$ denote its corresponding class label, where $J$ is the total number of classes.
 Let $h:\mathcal{X}_0 \rightarrow [J]$ be a hypothesis function that maps an input vector to a class label, and let $\mathcal{H}$ denotes the corresponding hypothesis class. Furthermore, let $P(\boldsymbol{x}^{(0)},y)$ denote the underlying joint distribution of the input-label pairs. 

The underlying data distribution $P$ is unknown. Instead, we are given a training dataset $\mathcal{D}=\{(\boldsymbol{x}^{(0)}_n, y_n)\}_{n=1}^N$, where each sample $(\boldsymbol{x}^{(0)}_n, y_n)$, for $n\in[N]$, is drawn independently and identically distributed (i.i.d.) from $P$. The training dataset is then used to construct a label predictor function, for which a DNN architecture is a particularly appropriate choice.

Broadly, most widely adopted neural network architectures can be regarded as stacks of computational blocks, each expressible as a function; consequently, a DNN admits a representation as a composition of multiple functions. Hereinafter, we consider the general formulation of a DNN with $L$ layers.

 For every $l \in [L]$ we denote $\boldsymbol{g}^{(l)}: \mathbb{R}^{d_{l-1}} \rightarrow \mathbb{R}^{d_{l}}$ to be a generally non-linear vector transformation in the $l$-th layer, where $d_{l-1}$ and $d_{l}$ are the input and output vector dimensions, respectively\footnote{For notational simplicity, we consider the inputs and outputs as vectors. However, for image data, the inputs and outputs may be matrices or tensors. The formulation presented in the remainder of the manuscript can be readily extended to accommodate matrix- or tensor-valued inputs and outputs.}. 
Based on the above definitions, the recursive formulation of a general DNN is obtained as follows
\begin{equation}\label{eq:gen dnn}
	\boldsymbol{x}^{(l)}
	:=
	\boldsymbol{g}^{(l)}\!\!\left(\boldsymbol{x}^{(l-1)}\right).
\end{equation}
For a classification task, the output of the $L$-th layer is mapped to a class label in $[J]$. In the following examples, we demonstrate how the general formulation of DNNs in \eqref{eq:gen dnn} reduces to \emph{Fully Connected Networks} (FCNs), and \emph{Convolutional Neural Networks} (CNNs).

\vspace{\baselineskip}
\noindent\textbf{Example 1: Fully Connected Networks}

For constructing FCNs, the nonlinear transformation $\boldsymbol{g}^{(l)}$, $l \in [L-1]$,  is defined as follows
\begin{equation}\label{eq:fcn recursion}
	\boldsymbol{g}^{(l)}\!\!\left(\boldsymbol{x}^{(l-1)}\right) := \boldsymbol{\sigma}\!\!\left(\boldsymbol{W}^{(l)}\boldsymbol{x}^{(l-1)} + \boldsymbol{b}^{(l)}\right),
\end{equation}
where $\boldsymbol{W}^{(l)}\in \mathbb{R}^{d_{l}\times d_{l-1}}$, and $\boldsymbol{b}^{(l)}\in \mathbb{R}^{d_{l}}$ are the $l$-th layer weight matrix and bias vector, respectively. The vector-valued function $\boldsymbol{\sigma}(\cdot)$ is computed by element-wise application of a non-linear real-valued function $\sigma$ to its input vector. 

Typically,  this non-linear function is \emph{Rectified Linear Unit} (ReLU), defined for a scalar input $z \in \mathbb{R}$ by
\begin{equation}\label{eq:relu}
	\sigma(z) := \max\{0, z\}.
\end{equation}
Now, let us explain how the last layer is treated in an FCN. We define the first transformation $\boldsymbol{g}_1^{(L)}$ in the $L$-th layer as follows
\begin{equation}\label{eq:vectorize}
	\boldsymbol{g}_1^{(L)}\!\!\left(\boldsymbol{x}^{(L-1)} \right) := \boldsymbol{\sigma}\!\!\left(\boldsymbol{W}^{(L)}  \boldsymbol{x}^{(L-1)} + \boldsymbol{b}^{(L)}\right),
\end{equation}
where $\boldsymbol{W}^{(L)} \in \mathbb{R}^{J \times d_{L-1}}$ and $\boldsymbol{b}^{(L)} \in \mathbb{R}^{J}$ denote the weight matrix and bias vector of the final fully connected layer, respectively. 
Finally
\begin{equation}\label{eq:final desicion}
	\boldsymbol{g}^{(L)}\!\!\left(\boldsymbol{x}^{(L-1)}\right) := \operatorname{argmax}_{j\in [J]} s_j\!\!\left(\boldsymbol{g}_1^{(L)}\!\!\left(\boldsymbol{x}^{(L-1)} \right)\right),
\end{equation}
where, for every $\boldsymbol{z}$ the Softmax function $s_j(\cdot)$ is defined as follows
\begin{equation}
	s_j(\boldsymbol{z}) := \frac{e^{z_j}}{\sum_{i=1}^{J}e^{z_i}},
\end{equation}
where $\boldsymbol{z} \in \mathbb{R}^J$ is a $J$-dimensional vector and $z_j$, $j\in[J]$ is the $j$-th element of $\boldsymbol{z}$.

The parameter set $ \Theta:= \{\boldsymbol{W}^{(l)}, \boldsymbol{b}^{(l)}\}_{l=1}^{L}$ comprises all trainable parameters of the FCN. These parameters are typically initialized randomly and subsequently optimized using a gradient-based optimization algorithm.

\vspace{\baselineskip}
\noindent\textbf{Example 2: Convolutional Neural Networks}

For each $l \in [L-1]$, we denote the convolutional kernel tensor by $\boldsymbol{W}^{(l)} \in \mathbb{R}^{a_l \times a_{l-1} \times K_l}$, where $a_{l-1}$ and $a_l$ denote the numbers of input and output channels, respectively, and $K_l$ denotes the kernel size. Since we consider the initial input to be a vector, we define $a_0 := 1$ for the initial input $\boldsymbol{X}^{(0)} \in \mathbb{R}^{a_0 \times d_0}$.

Moreover, let $\boldsymbol{b}^{(l)} \in \mathbb{R}^{a_{l}}$, $l\in [L]$, be the bias vector.
Then, the convolution operation denoted by $\boldsymbol{g}_1^{(l)}:\mathbb{R}^{a_{l-1} \times d_{l-1}} \rightarrow \mathbb{R}^{a_{l} \times d_{l}}$ is computed as follows
\begin{align}\label{eq:convolutional recursion}
	\left[\boldsymbol{g}_1^{(l)}\!\!\left(\boldsymbol{X}^{(l-1)}\right)\right]_{a,i}
	&:=
	b^{(l)}_{a}
	+
	\sum_{q=1}^{a_{l-1}}
	\sum_{k = 0}^{K_l - 1}
	\boldsymbol{X}^{(l-1)}_{q,i+k}
	\boldsymbol{W}^{(l)}_{a,q,k},
\end{align}
where $a \in [a_{l}]$, and $i \in [d_{l}]$.
Then, we define $\boldsymbol{g}^{(l)}$ as follows
\begin{equation}\label{eq:conv with relu}
	\boldsymbol{g}^{(l)}\!\!\left(\boldsymbol{X}^{(l-1)}\right)
	:=
	\boldsymbol{\sigma}\!\left(\boldsymbol{g}_1^{(l)}\!\!\left(\boldsymbol{X}^{l-1}\right)\right),
\end{equation}
where the activation function $\sigma(\cdot)$ is applied element-wise.
After the final convolutional layer, the output tensor $\boldsymbol{X}^{(L-1)}$ is flattened and fed into a classifier   (based on \eqref{eq:vectorize} and \eqref{eq:final desicion}) to produce the class predictions. 

The conventional training of a general DNN is based on updating its trainable parameters through \emph{Stochastic Gradient Descent} (SGD) and backpropagation. For DNNs with a large number of parameters, this process is computationally and time intensive. 

In the following sections, we introduce a new paradigm for learning DNNs that, instead of updating the node feature parameters, relies on identifying and compressing the information necessary for label prediction across all layers of the DNN. Later, we show that this new paradigm significantly reduces the computational burden of learning with DNNs.

\section{Supervised Node Compressing}\label{sec:node pruning}
In this section, we provide an intuition for how class labels can be learned from a randomly weighted DNN (or, more generally, a DNN with arbitrary weights) by \textit{compressing its node features} across all hidden layers, \textit{without updating the weights} through backpropagation or SGD.

According to \eqref{eq:gen dnn}, a DNN with $L$ layers consists of a sequence of node feature vectors $\{\boldsymbol{x}^{(l)}\}_{l=1}^L$, where each vector is constructed based on the output of the preceding layer. 
Our goal is to develop a method for compressing the node features at every layer of the DNN. We have observed, both theoretically and empirically, that an accurate method for compressing node features across all layers of a DNN can completely replace the conventional training of DNN weights using weight updates. Here, by compression, we mean reducing the dimensionality of a node feature vector by removing its less significant node features.

Let $\boldsymbol{X}^{(l)} \in \mathbb{R}^{N\times d_l}$ be the node-feature data matrix in the $l$-th layer, whose $n$-th row, $n\in[N]$, is the node-feature vector $\boldsymbol{x}_n^{(l)} \in \mathbb{R}^{d_l}$ obtained from the $n$-th input sample, with the corresponding label $y_n \in [J]$. Moreover, let $\boldsymbol{y}\in \mathbb{R}^N$ denote the vector of corresponding labels for all $N$ input samples.

At the $l$-th hidden layer of a DNN, $l\in [L]$, the relationship between node features and the label is assumed to follow the model
\begin{equation}\label{eq:system model}
	\boldsymbol{y} = \boldsymbol{X}^{(l)}\boldsymbol{\omega}^*_l + \boldsymbol{\xi}^{(l)},
\end{equation}
where $\boldsymbol{\xi}^{(l)}\sim\mathcal{N}(\boldsymbol{0}, \eta^2_l \boldsymbol{I}_{N \times N})$ is the noise vector with standard deviation $\eta_l$, and 
the vector $\boldsymbol{\omega}^*_l \in \mathbb{R}^{d_l}$ denotes the true, fixed, and unknown weight vector.

For the case that $d_l$, the dimension of $\boldsymbol{x}^{(l)}$ is sufficiently large, and the node features are constructed through random weights of the DNN, $\boldsymbol{\omega}^*_l$ will be a sparse vector\cite{malach2020proving}. This means only a subset $\mathcal{S}^*_l\subseteq[d_l]$ of its indices, with $\operatorname{card}(\mathcal{S}^*_l)=s^*_l$, correspond to nonzero entries. Therefore, $\mathcal{S}^*_l$ can be represented as follows:
\begin{equation}\label{eq:S_star}
	\mathcal{S}^*_l:= \left\{ s\in [d_l] \middle| \omega^*_s \neq 0 \right\},
\end{equation}
where $\omega^*_s$, $s\in[d_l]$, denotes the $s$-th element of $\boldsymbol{\omega}^*_l$. Since $\boldsymbol{\omega}^*_l$ is unknown, $\mathcal{S}^*_l$ is also unknown. If we had access to $\mathcal{S}^*_l$ for each $l\in[L]$, we could identify the most parsimonious subnetwork with the best label prediction performance. Therefore, we need to develop a method for estimating $\mathcal{S}^*_l$.

 In the $l$-th layer of a DNN with arbitrary weights in the hidden layers, we apply a linear model for label prediction based on the training data and obtain a weight vector $\hat{\boldsymbol{\omega}}_{l}\in \mathbb{R}^{d_l}$. Let $\hat{\omega}_i^{(l)}$, $i\in[d_l]$, denote the linear weight associated with the $i$-th node feature in the $l$-th hidden layer. 

Given the dataset $(\boldsymbol{X}^{(l)},\boldsymbol{y})$, the weight vector of the linear model is obtained as follows\footnote{In the following formulation, we obtain a single weight vector. However, for a dataset with $J$ classes, we apply one-hot encoding to the class labels and obtain $J$ weight vectors. This will be clarified in the rest of the paper.}
\begin{equation}\label{eq:omega hat}
	\hat{\boldsymbol{\omega}}_l = \arg\min_{\boldsymbol{\omega}\in \mathbb{R}^{d_l}} \left\lVert \boldsymbol{y} - \boldsymbol{X}^{(l)}\boldsymbol{\omega} \right\rVert_2^2.
\end{equation}
Based on these weights, we can devise a pruning mechanism to remove redundant node features and, consequently, the corresponding redundant nodes. 

The vector $\hat{\boldsymbol{\omega}}_l$ is no longer sparse, but it is not far from $\boldsymbol{\omega}_l^*$ in the $\ell_2$-norm sense. Therefore, it can be used for estimating $\mathcal{S}^*_l$.

To do so, we use a vector transformation $\boldsymbol{q}_N^{(l)}:\mathbb{R}^{d_l}\rightarrow\mathbb{R}^{d_l}$, referred to as the \emph{compression function}, which is defined below.
\begin{definition}\label{def:q bound}
	The sparse function $\boldsymbol{q}_N^{(l)}:\mathbb{R}^{d_l}\rightarrow \mathbb{R}^{d_l}$ is called a \emph{compression function} if for all $i\in[d_l]$, there exists an upper bound $\epsilon_N^{(l)}=o(1)$ such that
\begin{align}\label{eq:q neighbour}
\left\lVert \boldsymbol{q}_N^{(l)}(\hat{\boldsymbol{\omega}}_l)-\hat{\boldsymbol{\omega}}_l \right\rVert_2 \leq \epsilon_N^{(l)}.
\end{align}
\end{definition}
 From \eqref{eq:q neighbour}, it follows that, $\boldsymbol{q}_N^{(l)}(\hat{\boldsymbol{\omega}}_l)$ remains close to $\hat{\boldsymbol{\omega}}_l$ and lies within its $\epsilon_N^{(l)}=o(1)$ neighborhood\footnote{Note that in Definition \ref{def:q bound}, we have stated that $\boldsymbol{q}_N^{(l)}(\hat{\boldsymbol{\omega}}_l)$ is sparse. However, we have not specified the degree of this sparsity. From the proof of Theorem \ref{thm:q bound}, it follows that as $N \rightarrow \infty$, $\hat{\boldsymbol{\omega}}^{(l)} \rightarrow \boldsymbol{\omega}^*_l$, and, at the same time, $\epsilon_N^{(l)}$ converges to $0$. Therefore, $\boldsymbol{q}_N^{(l)}(\hat{\boldsymbol{\omega}}_l)$ is forced to attain the same sparsity level as $\boldsymbol{\omega}^*_l$ in the limit.}.
 Note that $\boldsymbol{q}_N^{(l)}(\hat{\boldsymbol{\omega}}_l)$ is sparse, and will be constructed in a way that $\text{card}\!\left(\text{supp}(\boldsymbol{q}_N^{(l)}\left(\hat{\boldsymbol{\omega}}_l)\right)\right) < \text{card}\!\left(\text{supp}(\hat{\boldsymbol{\omega}}_l)\right)$.

Given $\boldsymbol{q}_N^{(l)}(\hat{\boldsymbol{\omega}}_l)$, we define $\mathcal{S}^{(q)}_l$ as an estimate of $\mathcal{S}^*_l$ as follows
\begin{align}\label{eq:s hat}
    \mathcal{S}^{(q)}_l = \left\{i\in[d_l] \middle| \left[\boldsymbol{q}_N^{(l)}(\hat{\boldsymbol{\omega}}_l)\right]_i \neq 0\right\}.
\end{align}
And, given $\mathcal{S}^{(q)}_l$, the node-feature vector $\boldsymbol{x}^{(l)}$ is pruned as follows
\begin{equation}\label{eq:xtilde def}
	\tilde{\boldsymbol{x}}^{(l)} := \left[\boldsymbol{x}^{(l)}\right]_{\mathcal{S}^{(q)}_l},
\end{equation}
where $\tilde{\boldsymbol{x}}^{(l)}$ is the compressed (or pruned) node feature vector in the $l$-th layer.

Based on \eqref{eq:gen dnn} and \eqref{eq:xtilde def}, the progressive compressing of a DNN with arbitrary weights can be formulated as follows
\begin{equation}\label{eq:multilayer pruning}
	\tilde{\boldsymbol{x}}^{(l)} = \left[\boldsymbol{g}^{(l)}\!\left(\tilde{\boldsymbol{x}}^{(l-1)}\right)\right]_{\mathcal{S}^{(q)}_l},
\end{equation}
where $l\in [L]$ and we set $\tilde{\boldsymbol{x}}^{(0)}:= \boldsymbol{x}^{(0)}$.
In \eqref{eq:multilayer pruning}, the \textit{compressed} output of the $(l-1)$-th layer is fed into the $l$-th layer transformation, and the resulting output is subsequently compressed. This strategy succeeds when the features built from earlier representations carry greater predictive value. Nonetheless, the act of composing new features can reduce the influence of beneficial features discovered in prior layers. 

To alleviate this issue, we modify \eqref{eq:gen dnn} to construct the layers of our DNN. Let $\tilde{\boldsymbol{x}}^{(l-1)} \in \mathbb{R}^{\tilde{d}_{l-1}}$, where $\tilde{d}_{l-1} = \operatorname{card}(\mathcal{S}^{(q)}_{l-1})$, denote the compressed or pruned node features of the $(l-1)$-th layer. Let $\boldsymbol{g}^{(l)}: \mathbb{R}^{\tilde{d}_{l-1}} \rightarrow \mathbb{R}^{d_l}$ denote the $l$-th layer transformation of our DNN, which generates $d_l$ node features based on randomly generated weights. To construct the complete vector of node features, denoted by $\boldsymbol{x}^{(l)}$, we augment the output of the layer transformation $\boldsymbol{g}^{(l)}(\cdot)$ with $\tilde{\boldsymbol{x}}^{(l-1)}$, the retained node features from the previous layer, as follows\footnote{In \eqref{eq:residual augmentation}, we concatenate the features of the previous layer with those of the current layer to preserve the features of the previous layer that have a significant impact on label prediction. The intuition behind our approach is similar to that of residual connections. However, the formulation is not identical, since in residual connections the features of the previous layers are added to the next layer rather than concatenated. }:
\begin{equation}\label{eq:residual augmentation}
	\boldsymbol{x}^{(l)} = \begin{bmatrix}
\boldsymbol{g}^{(l)}\!\!\left(\tilde{\boldsymbol{x}}^{(l-1)}\right) \\
\tilde{\boldsymbol{x}}^{(l-1)}
\end{bmatrix}.
\end{equation}
The pruning operation is then applied to the complete node-feature vector in \eqref{eq:residual augmentation}. 

\begin{figure}
	\centering
	
    \subfloat[]{\includegraphics[width=0.7\linewidth]{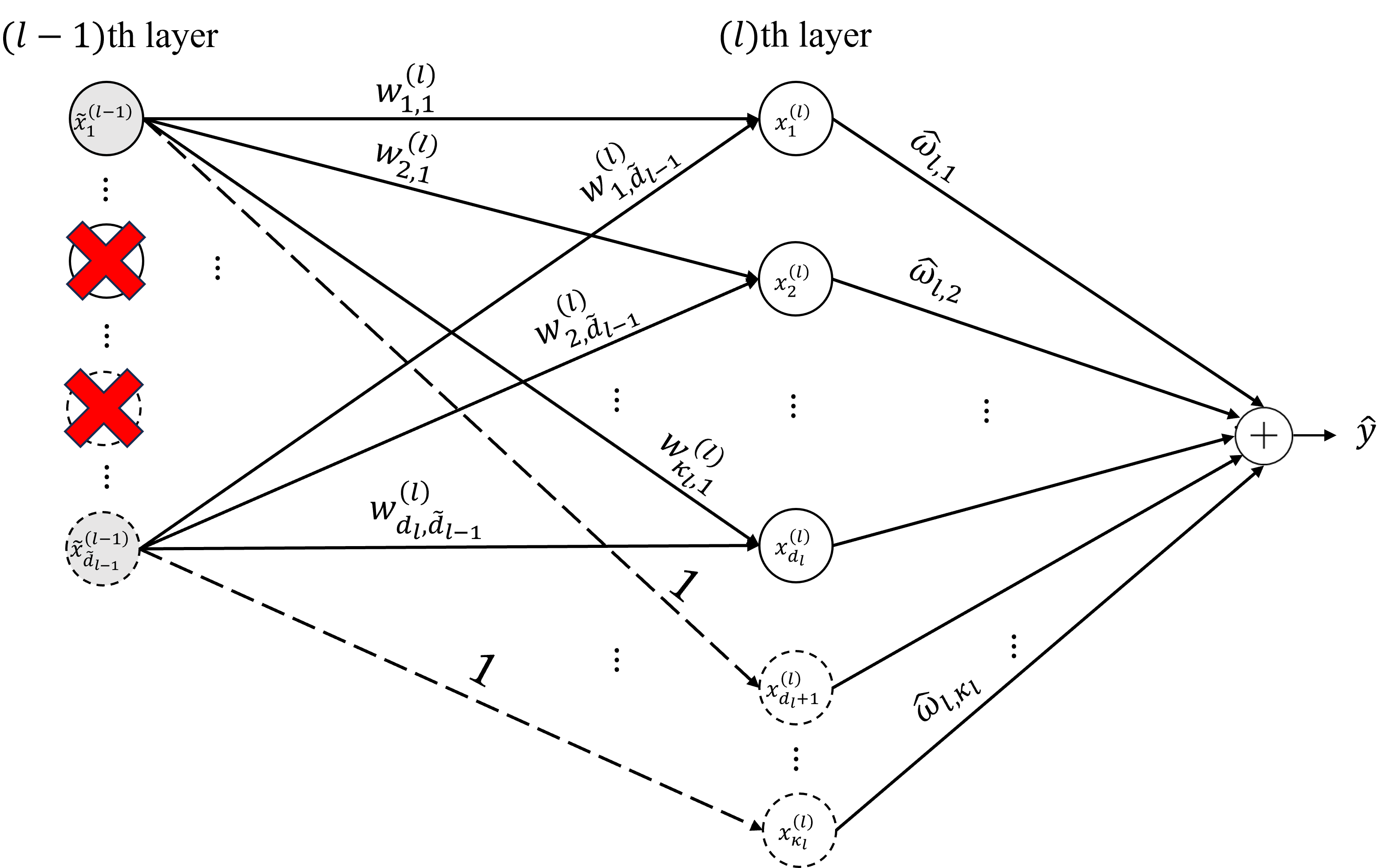}
		\label{fig:intuition_fcn}}
	\vfil
	% Second subfigure
	\subfloat[]{\includegraphics[width=0.7\columnwidth]{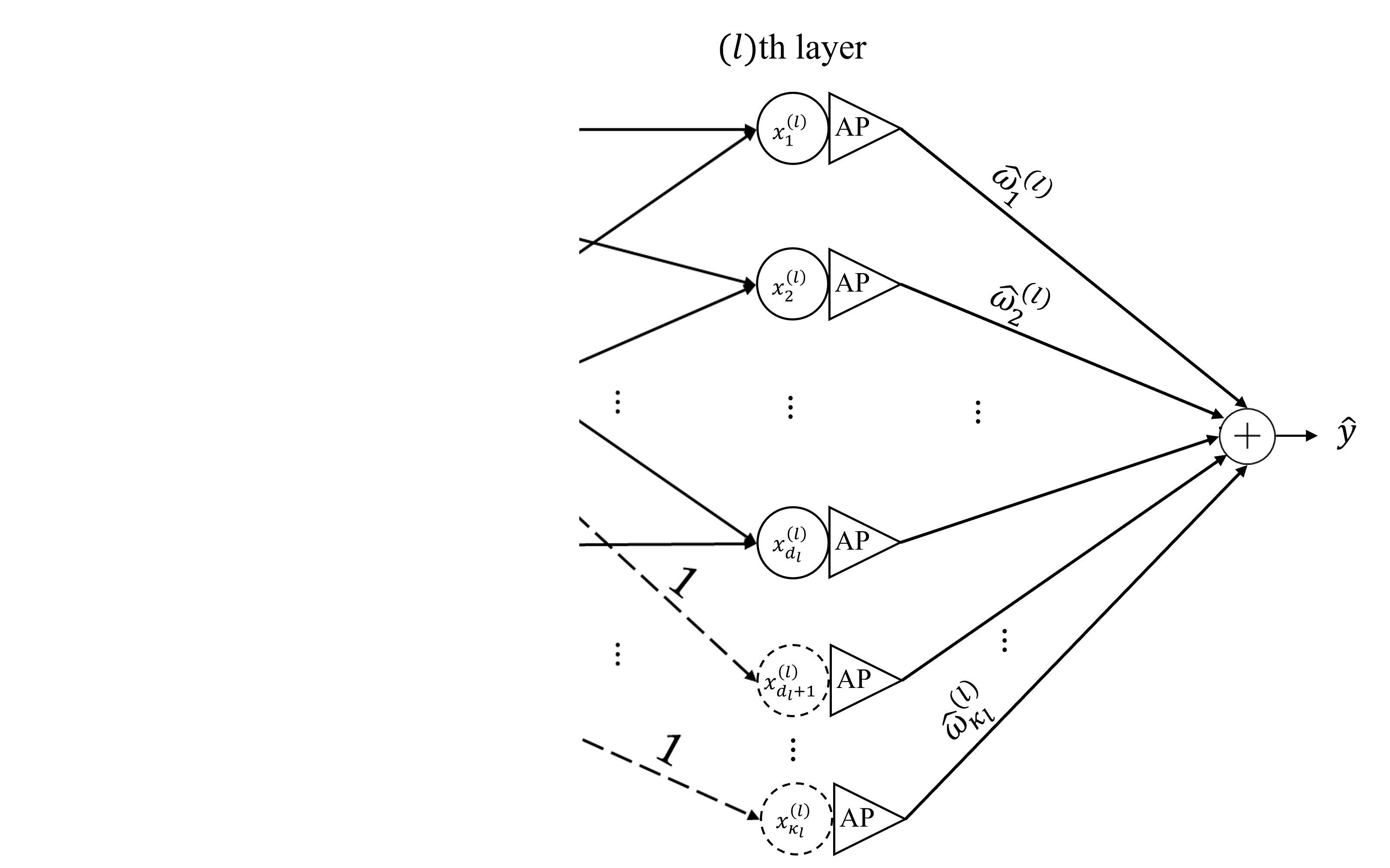}%
		\label{fig:intuition_cnn}}
	\caption{Intuition for learning without updating the network weights in the hidden layers. (a) In each layer of the FCN architecture, we assume that the layer weights are fixed after their initial random selection. Instead, the output node features are compressed by learning a compression function using a simple linear model. The compression function is then used to prune the node features. The retained node features and their transformed versions by the $l$-th layer are concatenated and used as the input for the next round of pruning. (b) For CNNs, before applying pruning, we apply global average pooling to convert the feature map of each node into a scalar.}
	\label{fig:intuition}
\end{figure}

The process described above is illustrated intuitively in Fig. \ref{fig:intuition}. The nodes represented by circles with solid edges are constructed by the layer transformation $\boldsymbol{g}^{(l)}(\cdot)$ using randomly generated weights. The nodes represented by circles with dashed edges simply copy the retained node features from the previous layer, and their corresponding input weights are therefore set to $1$. The nodes marked with crosses are the node features pruned in the previous layer. Note that, for the nodes represented by dashed edges, no nonlinear transformation is applied; only the retained node features from the previous layer are carried forward to the current $(l)$-th layer. In the $(l)$-th layer, $\kappa_l$ node features are generated by the layer transformation, while a copy of the retained node-feature vector $\tilde{\boldsymbol{x}}^{(l-1)}$ is also included. Therefore, the total dimension of the $(l)$-th layer is 
\begin{align}\label{eq:lite dim}
     \kappa_l = d_l + \tilde{d}_{l-1}.
\end{align}
For CNNs, since the output of each node is a feature map, before applying pruning in Fig. \ref{fig:intuition}(b), we apply \emph{global average pooling} (AP), represented by a triangle symbol, to convert each feature map into a scalar.

We call the above method for compressing redundant nodes in hidden layers of a DNN, as \emph{Layerwise wInning Ticket Estimator} (LITE). A summary of the LITE algorithm is provided in Algorithm \ref{alg:lite}.

\begin{algorithm}[t]
	\caption{Layerwise wInning Ticket Estimator (LITE)}
	\label{alg:lite}
	\begin{algorithmic}[1]
		\Require Data pair $(\boldsymbol{X},\boldsymbol{y})$, Number of layers $L$, Number of generated random nodes $\kappa_l$, $l\in [L]$, in each layer, and the compression function $\boldsymbol{q}_N^{(l)}$ that is defined in Definition \ref{def:q bound}.
		\Ensure An $L$-layer DNN with the parameter set $\Theta$ generated by successive pruning of randomly weighted node features. 
		\State $l \gets 1$, $\Theta\gets \emptyset$.
		\For{$l = 1, \ldots, L$}
		\State Compute $\boldsymbol{X}^{(l)}$ by applying \eqref{eq:residual augmentation} to all $N$ input
        \Statex \hspace{\algorithmicindent}samples, incorporating $\kappa_l$ new randomly weighted 
        \Statex \hspace{\algorithmicindent}node features with parameters $\Theta^{(l)}$.
        \State Apply the pair $(\boldsymbol{X}^{(l)},\boldsymbol{y})$ to the linear optimization \eqref{eq:omega hat} 
		\Statex \hspace{\algorithmicindent}to obtain the weight vector $\hat{\boldsymbol{\omega}}_{l}$.
		\State Prune the redundant node features based on the weight 
        \Statex \hspace{\algorithmicindent}vector $\hat{\boldsymbol{\omega}}_{l}$ by applying \eqref{eq:s hat} and  \eqref{eq:xtilde def} to obtain the set 
		\Statex \hspace{\algorithmicindent}of retained  node indices $\mathcal{S}^{(q)}_l$, and  the retained nodes
        \Statex \hspace{\algorithmicindent}parameters $\tilde{\Theta}^{(l)}\subseteq \Theta^{(l)}$.
		\State Obtain $\tilde{\boldsymbol{X}}^{(l)}$ from $\boldsymbol{X}^{(l-1)}$ by removing the columns  \Statex \hspace{\algorithmicindent}that their indices are not in $\mathcal{S}^{(q)}_l$.
		\State $\Theta \gets \tilde{\Theta}^{(l)} \cup \Theta$
		\EndFor
		\State \Return $\Theta$
	\end{algorithmic}
\end{algorithm}

 In the next section, we show that, given sufficient training data, the estimate $\mathcal{S}^{(q)}_l$ produced by LITE is close to the true support $\mathcal{S}^*_l$ with high probability. Consequently, LITE is a consistent algorithm that identifies the winning ticket of the SLTH within a sufficiently large randomly weighted DNN.

\section{Theoretical Analysis}\label{sec:theory}
In this section, we establish the theoretical foundations of learning through node compression in DNN layers, providing an alternative perspective to traditional learning via SGD and backpropagation. The analysis is first developed for networks with a single hidden layer and is then extended to DNNs containing an arbitrary number of hidden layers.

\subsection{Single layer Compression}
For evaluating the quality of the estimation of $\mathcal{S}^*_l$ using $\boldsymbol{q}_N^{(l)}(\hat{\boldsymbol{\omega}}_l)$, we need to make two assumptions about the data matrix $\boldsymbol{X}^{(l)}$.
\begin{assumption}[\citenum{raskutti2011minimax}]\label{assm:column norm}
	There exists a constant $\alpha_c > 0$ such that 
	\begin{equation}
		\frac{1}{\sqrt{N}} \max_{j\in [d_l]}   \left\lVert \boldsymbol{X}_{:,j}^{(l)} \right\rVert_2  \le \alpha_c.
	\end{equation}
\end{assumption}
Assumption \ref{assm:column norm} can be simply achieved by normalizing the columns of $\boldsymbol{X}^{(l)}$. 
\begin{assumption}[\citenum{raskutti2011minimax}]\label{assm:sprs eig cond}
	There exists a constant $\alpha > 0$ such that 
	\begin{equation}
		\frac{1}{\sqrt{N}} \left\lVert \boldsymbol{X}^{(l)}\boldsymbol{\theta} \right\rVert_2  \ge \alpha \lVert \boldsymbol{\theta}\rVert_2 \qquad \forall \boldsymbol{\theta} \in \mathbb{R}^{d_l}.
	\end{equation}
\end{assumption}
Assumption \ref{assm:sprs eig cond} guarantees that the columns of $\boldsymbol{X}^{(l)}$ are well conditioned and the smallest singular value of $\boldsymbol{X}^{(l)}$ is not equal to $0$. Since $\boldsymbol{X}^{(l)}$ is the input, this condition can be satisfied by a simple preprocessing like random projection \cite{baraniuk2008simple,krahmer2011new}. Alternatively, one can enforce the lower bound by applying the ridge regularization to the data $\boldsymbol{X}^{(l)}$ during the training of the classification weights \cite{zou2005regularization}. Finally, removing highly correlated columns \cite{tropp2004greed} of $\boldsymbol{X}^{(l)}$, can be applied for the establishment of Assumption \ref{assm:sprs eig cond}.

Based on the above assumptions, we state the following theorem.
\begin{theorem}\label{thm:q bound}
	Suppose that Assumptions \ref{assm:column norm} and \ref{assm:sprs eig cond} hold, $\boldsymbol{q}_N^{(l)}$ is a compression function according to Definition \ref{def:q bound}, and $\boldsymbol{\omega}_l^*, \hat{\boldsymbol{\omega}}_l \in \mathbb{R}^{d_l}$. Then there exist universal positive constants $\bar{c}$, $c_1$, and $c_2$ such that
	\begin{align}\label{eq:q pac}
		\mathbb{P}&\!\left( \left\lVert \boldsymbol{q}_N^{(l)}\left(\hat{\boldsymbol{\omega}}_l\right) - \boldsymbol{\omega}^*_l \right\rVert_2 \le \nu_N^{(l)} \right)>
		  1 - \delta_l,
	\end{align}
where 
\begin{align}\label{eq:nu n l}
	\nu_N^{(l)} := \left(\bar{c}\frac{\alpha_c \eta^2_l}{\alpha^4} \frac{d_l\ln{d_l}}{N}\right)^{0.5} + \epsilon_N^{(l)},
\end{align}
and
\begin{align}\label{eq:delta l}
	\delta_l := c_1 e^{-c_2 \ln{d_l}}. 
\end{align}
\end{theorem}
\begin{proof}
	See Appendix \ref{app:thm1-proof}.
\end{proof}
The PAC bound in \eqref{eq:q pac} states that, given sufficient training data, the output of the compression function used for pruning is, with high probability, close to the unknown underlying sparse weight vector $\boldsymbol{\omega}^*_l$. Consequently, as $N$ increases, it becomes increasingly likely that $\mathcal{S}^{(q)}_l$ contains the same elements as $\mathcal{S}^*_l$. 

An immediate consequence of Theorem \ref{thm:q bound} is the consistency of the estimator $\boldsymbol{q}_N^{(l)}(\hat{\boldsymbol{\omega}}_l)$, as stated in the following corollary.
\begin{corollary}\label{cor:q consist}
	Under the assumptions of Theorem \ref{thm:q bound}, it follows that, as $N \rightarrow \infty$, $\boldsymbol{q}_N^{(l)}(\hat{\boldsymbol{\omega}}_l)$ converges in probability to $\boldsymbol{\omega}^*_l$ in the $\ell_2$-norm. Consequently, $\mathcal{S}^{(q)}_l = \mathcal{S}^*_l$ as $N \rightarrow \infty$.
\end{corollary}
\begin{proof}
See Appendix \ref{app:corr1}.
\end{proof}

Based on the above analysis, it follows that a hidden layer of a DNN may be compressed in a manner that preserves the most informative node features with high probability. We now extend this result to the case of deep neural networks comprising multiple hidden layers.

\subsection{Extension to the multi-layer case}
In the following theorem, we establish a PAC bound on the quality of compression across all layers of a DNN.
\begin{theorem}\label{thm:multilayer q bound}
	Suppose Assumptions \ref{assm:column norm} and \ref{assm:sprs eig cond} hold, and $\boldsymbol{q}_N^{(l)}(\hat{\boldsymbol{\omega}}_l)$, $l\in [L]$, is a compression function according to Definition \ref{def:q bound}.
	Let us define the predicates $\mathsf{F}_l$, $l\in [L]$, as follows
	\begin{equation}\label{eq:al}
		\mathsf{F}_l := \left(\left\lVert \boldsymbol{q}^{(l)}_N\!\left(\hat{\boldsymbol{\omega}}_l\right) - \boldsymbol{\omega}^*_l \right\rVert_2 \le \nu_N^{(l)} \right),
	\end{equation}
where $\nu_N^{(l)}$ is defined as \eqref{eq:nu n l}. Then, it follows that
	\begin{equation}\label{eq:Fl L}
		\mathbb{P}\left(\bigwedge_{l=1}^L \mathsf{F}_l \right)\ge 1 - \sum_{l=1}^{L} \delta_l,
	\end{equation}
where $\delta_l$ is defined in \eqref{eq:delta l}.
\end{theorem}
\begin{proof}
	See Appendix \ref{app:thm2}.
\end{proof}
An immediate consequence of Theorem \ref{thm:multilayer q bound} is the consistency of the estimators $\boldsymbol{q}_N^{(l)}(\hat{\boldsymbol{\omega}})$, $l\in[L]$, across all layers of a DNN. This consistency is formally stated in the following corollary.
\begin{corollary}\label{cor:multi cons}
	Under the assumptions of Theorem \ref{thm:multilayer q bound}, it follows that as $N\rightarrow \infty$, $\mathbb{P}\!\left(\bigwedge_{l=1}^L \mathsf{F}_l \right) \rightarrow 1$. Equivalently, for $N\rightarrow \infty$, $\mathbb{P}\!\left(\bigwedge_{l=1}^L \left\{\mathcal{S}^{(q)}_l = \mathcal{S}^*_l\right\}\right) \rightarrow 1$.
\end{corollary}
\begin{proof}
	See Appendix \ref{app:corr2}.
\end{proof}
Based on Corollary \ref{cor:multi cons}, in the presence of sufficiently large training data, the compression function identifies the most parsimonious node features across all layers of the randomly weighted DNN, and, as a result, LITE approaches the\textit{ most parsimonious winning ticket}.

So far, we have considered the compression function $\boldsymbol{q}_N^{(l)}$ in its general form. In the next section, we provide an instantiation for this function, based on Definition \ref{def:q bound}.

\section{An Instantiation of the Compression Function}\label{sec:lite}
In this section, we provide an instantiation of the compression function $\boldsymbol{q}_N^{(l)}(\hat{\boldsymbol{\omega}}_l)$ that satisfies Definition \ref{def:q bound}. 

A straightforward approach for constructing $\boldsymbol{q}_N^{(l)}(\hat{\boldsymbol{\omega}}_l)$ is through hard thresholding as follows
\begin{align}\label{eq:thr q}
\left[\boldsymbol{q}_N^{(l)}(\hat{\boldsymbol{\omega}}_l)\right]_i = 
\begin{cases}
    \hat{\omega}_{l,i}, & |\hat{\omega}_{l,i}|>\tau_N,\\
    0, & \text{O.W.}
\end{cases},
\end{align}
where $i\in[d_l]$ and $\tau_N>0$ is a positive function of $N$ of order of $o(1)$. The quantity $\tau_N$ in \eqref{eq:thr q} serves as a threshold for determining which weights are significant and should therefore be retained, and which weights are insignificant and should be set to $0$.
Based on \eqref{eq:thr q}, it follows that
\begin{align}\label{eq:tau_N}
    \left\lVert \boldsymbol{q}_N^{(l)}(\hat{\boldsymbol{\omega}}_l) - \hat{\boldsymbol{\omega}}_l \right\rVert_2 \le \sqrt{\kappa_l}~ \tau_N,
\end{align}
where $\kappa_l$ denotes the number of node features generated by the layer transformation in the $l$-th layer, as specified in \eqref{eq:lite dim}. Based on \eqref{eq:tau_N}, since $\tau_N$ is of order $o(1)$, Definition \ref{def:q bound} is satisfied, and $\boldsymbol{q}_N^{(l)}(\hat{\boldsymbol{\omega}}_l)$ in \eqref{eq:thr q}, obtained through hard thresholding, is a compression function. Consequently, Theorem \ref{thm:q bound}, Theorem \ref{thm:multilayer q bound}, Corollary \ref{cor:q consist}, and Corollary \ref{cor:multi cons} all remain valid for the compression function in \eqref{eq:thr q} with threshold $\tau_N = o(1)$.

%For example, for the choice $\tau_N = \gamma \frac{1}{\sqrt{N}}$, where $\gamma > 0$ is a constant, Theorem 2.1 of \cite{giurcanu2016thresholding} establishes that $\mathbb{P}[\hat{\mathcal{S}} = \mathcal{S}^*]\rightarrow 1$, where $\hat{\mathcal{S}}$ denotes the index set of the nonzero elements of $\boldsymbol{q}_N^{(l)}(\hat{\boldsymbol{\omega}}_l)$ defined in \eqref{eq:thr q}.

From Theorem \ref{thm:q bound}, setting $\tau_N := \gamma \frac{1}{\sqrt{N}}$, where $\gamma > 0$ is a constant, would be reasonable. However, in practice, determining a suitable value for the constant $\gamma$ requires cross-validation, which can be time-consuming. 

To address this issue, inspired by \cite{erocket}, we adaptively determine the threshold by identifying the knee points of the weight vector $\hat{\boldsymbol{\omega}}_{l}$, which is defined in \eqref{eq:omega hat}, after sorting its elements in ascending order.

Since we consider the case of multi-class classification datasets, instead of a single weight vector $\hat{\boldsymbol{\omega}}_l \in \mathbb{R}^{\kappa_l}$, we have $J$ weight vectors $\hat{\boldsymbol{\omega}}_l^{(j)} \in \mathbb{R}^{\kappa_l}$, $j \in [J]$, where each vector corresponds to the binary classification of one class (e.g., $j \in [J]$) against the remaining classes. These weights are obtained by applying one-hot encoding to the labels of the multi-class classification dataset.

\begin{figure}
	\centering
	\includegraphics[width=0.7\linewidth]{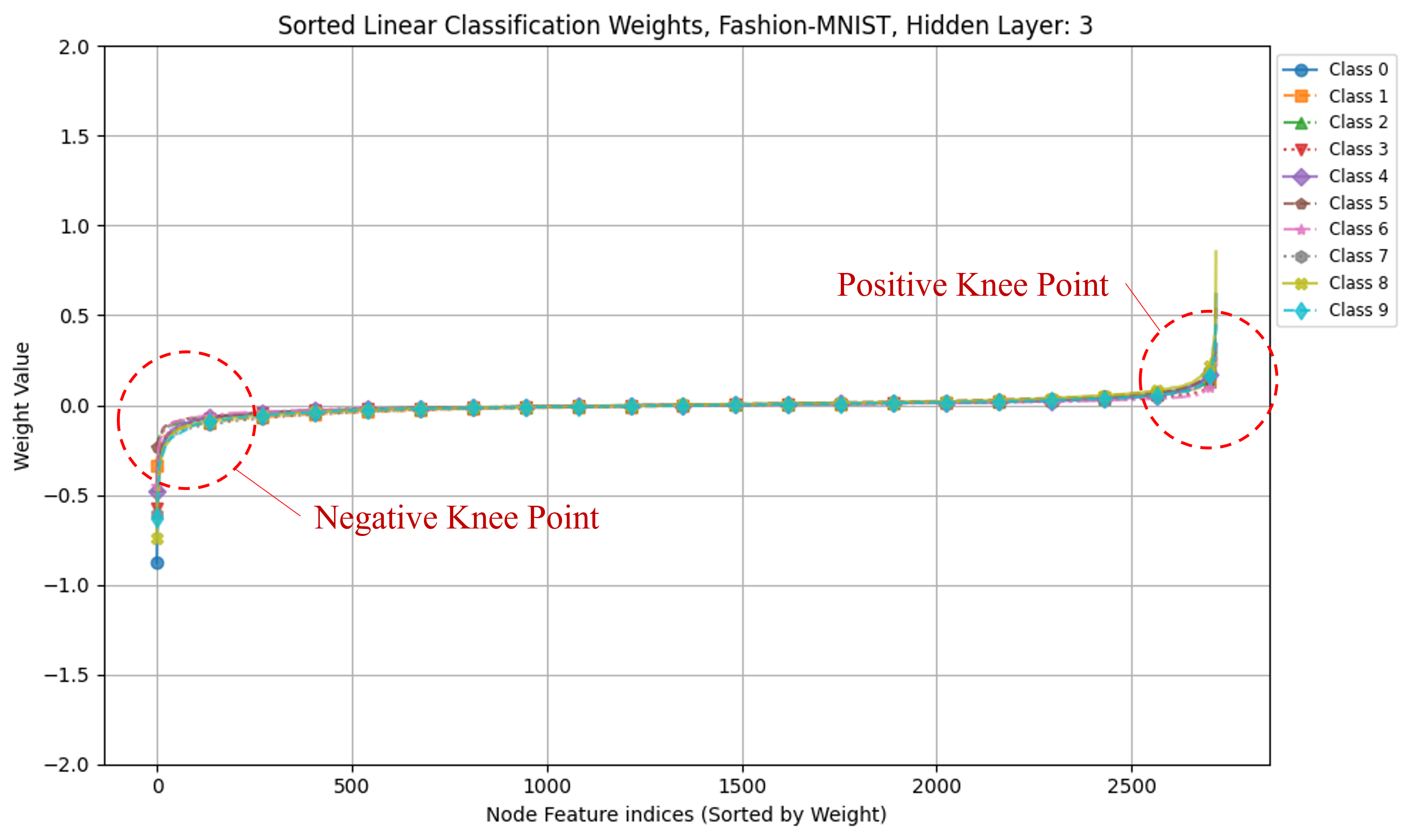}
	\caption{An example plot of the sorted classification weights associated with the node features features in a hidden layer of a DNN. The results are obtained from an experiment in which LITE-CNN is applied to the 3rd hidden layer of a randomly weighted CNN on the Fashion-MNIST dataset.}
	\label{fig:cnnweightplot}
\end{figure}

Let $\boldsymbol{r}^{(j)}_l\in [\kappa_l]^{\kappa_l}$ denote an ordering of the node features weights in a way that
\begin{equation}\label{eq:w sorted}
	\hat{\omega}^{(j)}_{l,r_1}\le \hat{\omega}^{(j)}_{l,r_2}\le \dots \le \hat{\omega}^{(j)}_{l,r_{\kappa_l}},
\end{equation}
where $\hat{\omega}^{(j)}_{l,i}$, $i\in[\kappa_l]$ is the $i^{th}$ element of $\hat{\boldsymbol{\omega}}^{(j)}_l$, and $r_i$, $i\in[\kappa_l]$ is the $i^{th}$ element of $\boldsymbol{r}^{(j)}_l$.
As shown in Fig. \ref{fig:cnnweightplot}, after sorting all the weight vectors $\{\hat{\boldsymbol{\omega}}_{l}^{(j)}\}_{j=1}^J$ according to \eqref{eq:w sorted}, the plot of these sorted weight vectors exhibits positive and negative knee points at levels $\tau_{N,+}$ and $-\tau_{N,-}$, respectively.

The randomly weighted nodes whose classification weights lie between these two knee points have an insignificant impact on label prediction and can therefore be safely removed. Finally, we take the union of all remaining indices obtained from all $J$ sorted weight vectors.

\begin{figure}
    \centering
    \includegraphics[width=0.7\linewidth]{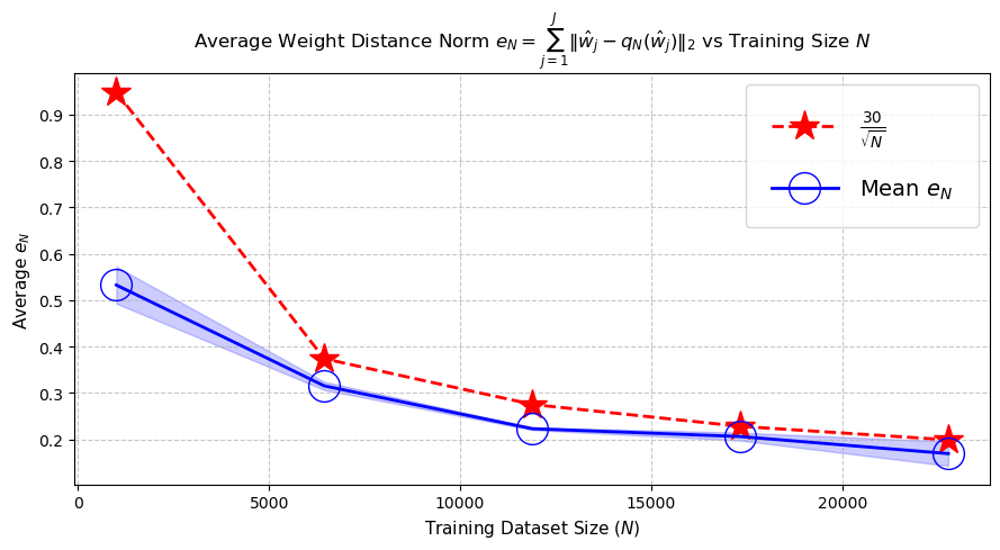}
    \caption{Comparing the distance between $\boldsymbol{q}_N(\hat{\boldsymbol{\omega}})$, constructed using knee-point detection, and $\hat{\boldsymbol{\omega}}$ for different training set sizes on the MNIST dataset.}
    \label{fig:tau_N}
\end{figure}

Let $\tau_N := \max\{\tau_{N,-},\tau_{N,+}\}$. Then, as shown in Fig. \ref{fig:tau_N}, the threshold determined by these knee points decreases as $N$ increases. Therefore, the condition in Definition \ref{def:q bound} is also satisfied when the threshold is determined by knee-point detection over $\hat{\boldsymbol{\omega}}^{(j)}_l$, $j\in [J]$. Hence, knee-point detection also yields a valid compression function. In the remainder of this section, we formally construct the compression function based on knee-point detection.


Let $n_{l}^{j}$ and $p_{l}^{j}$ denote the negative and positive knee points indices in the ordering $\boldsymbol{r}^{(j)}_l$, respectively. Then, $\mathcal{S}^{(q)}_{l,j}$, the set of retained randomly weighted nodes in the $l$-th layer according to the $j$-th linear classification weight vector, is computed as follows
\begin{equation}
	\mathcal{S}^{(q)}_{l,j} := \left\{r_1, r_2, \dots, r_{n_l^{j}}\right\} \cup \left\{r_{p_l^{j}}, r_{p_l^{j}+1}, \dots, r_{\kappa_l}\right\}.
\end{equation} 
Then, $\mathcal{S}_l$, the set of retained features in the $l$-th layer, is obtained as follows
\begin{equation}\label{eq:retained features}
	\mathcal{S}^{(q)}_{l} := \bigcup_{j\in [J]} \mathcal{S}^{(q)}_{l,j}.
\end{equation}

 Finally, the instantiation of $\boldsymbol{q}_N^{(l)}$ is computed as follows
 \begin{align}\label{eq:instantiation}
     \left[\boldsymbol{q}_N^{(l)}\!\!\left(\hat{\boldsymbol{\omega}}_l^{(j)}\right)\right]_i = 
     \begin{cases}
        \hat{\omega}_{l,i}^{(j)}, & i\in \mathcal{S}^{(q)}_{l,j},\\
        0, & \text{O.W.}
    \end{cases},
 \end{align}
where $j\in [J]$, $i\in[\kappa_l]$, and $\hat{\mathcal{S}}_l$ is computed according to \eqref{eq:w sorted}--\eqref{eq:retained features}.

In the following section, we empirically study the performance of LITE method over some publicly available datasets.

\section{Experimental Results}\label{sec:exp results}
In this section, we study the performance of LITE for image classification over four publicly available datasets: MNIST \cite{lecun1998gradient}, Fashion-MNIST \cite{xiao2017fashion}, CIFAR10 \cite{krizhevsky2009learning}, and CIFAR100 \cite{krizhevsky2009learning}.

We have implemented LITE, based on Algorithm \ref{alg:lite}, with a maximum of $L = 10$ layers and the number of randomly weighted convolutional filters set to $d_l = 300$, $l \in [10]$, in each layer, where each convolutional filter has a height and width of 3. 

All the random weights in DNN are generated i.i.d. from a Gaussian distribution with mean $0$ and standard deviation $0.01$. 

In this setting, the convolutional filters are regarded as the network nodes. After applying global average pooling to the feature map generated by each convolutional filter, we obtain a 300-dimensional node-feature vector. 

Since LITE is applied to convolutional filters, we refer to it as LITE-CNN in our figures and tables. Note that the total width of each layer of LITE-CNN, denoted by $\tilde{d}_l$, is determined adaptively by pruning the $\kappa_l$ node features, where $\kappa_l$ is defined in \eqref{eq:lite dim}.

For the baseline comparison, we construct a CNN with up to $L = 10$ hidden layers, each containing $d_l = 300$, $l\in [L]$.
 This network is trained using SGD and backpropagation, with a learning rate of $10^{-3}$ and the cross-entropy loss function for empirical risk minimization. 
 
 In our figures and tables, we refer to this network as the \emph{Conventional CNN}\footnote{Note that, for both the Conventional CNN and LITE-CNN, we do not use any data augmentation techniques, pretrained weights, or transfer learning. Both methods are implemented entirely from scratch.}. The number of training epochs for both the \emph{Conventional CNN} and LITE-CNN is set to 20 per added hidden layer.

\begin{table*}
\centering
\caption{Comparison of the performance of LITE-CNN with conventional CNN. The number of layers and the number of nodes are $L=10$ and $d_l= 300$, $l\in [L]$, respectively. For LITE-CNN, the width of the layer transformation is set to $\kappa_l = 300$ for all $l\in[L]$.}
\label{tab:lite-cnn comparison}
\vspace{6pt}
\renewcommand{\arraystretch}{1.25}
\begin{tabular}{!{\vrule width 0.7pt}c!{\vrule width 0.7pt}c!{\vrule width 0.7pt}c!{\vrule width 0.7pt}c!{\vrule width 0.7pt}c!{\vrule width 0.7pt}c!{\vrule width 0.7pt}}
\Xhline{0.7pt}
\textbf{Method} & \textbf{Metric} & \textbf{MNIST} & \textbf{Fashion-MNIST} & \textbf{CIFAR10} & \textbf{CIFAR100} \\ \Xhline{0.7pt}
\multirow{4}{*}{\textbf{LITE-CNN}} 
 & Accuracy (\%) & $\mathbf{99.29} \pm 0.04$ & $\mathbf{91.97} \pm 0.21$ & $74.12 \pm 0.32$ & $\mathbf{46.08} \pm 0.04$ \\ \cline{2-6} 
  & Pruning Rate (\%) & $60.54 \pm 1.57$ & $56.97 \pm 1.18$ & $45.89 \pm 1.04$ & $79.63 \pm 0.73$\\ \cline{2-6} 
  & Training Time (s) & $\mathbf{607.12} \pm 11.43$ & $\mathbf{671.81} \pm 27.29$ & $\mathbf{766.28} \pm 21.6$ & $\mathbf{475.83} \pm 21.6$\\ \cline{2-6}
  & Test Time (s) & $\mathbf{2.44} \pm 0.09$ & $\mathbf{2.54} \pm 0.09$ & $\mathbf{3.58} \pm 0.32$ & $\mathbf{2.73} \pm 0.32$\\ \hline
\multirow{3}{*}{\textbf{Conventional CNN}} 
 & Accuracy (\%) & $99.24 \pm 0.1$ & $91.7 \pm 0.24$ & $\mathbf{76.94} \pm 0.93$ & $45.63 \pm 0.91$ \\ \cline{2-6} 
 & Training Time (s) & $2771.93 \pm 10.96$ & $2762.71 \pm 4.32$ & $2974.01 \pm 5.73$ & $2961.29 \pm 2.02$\\ \cline{2-6}
 & Test Time (s) & $8.73 \pm 0.04$ & $8.72 \pm 0.12$ & $11.22 \pm 0.05$ & $11.24 \pm 0.15$\\ \Xhline{0.7pt}
\end{tabular}
\end{table*}

In Table \ref{tab:lite-cnn comparison}, we compare the performance of LITE-CNN with that of the Conventional CNN on four publicly available datasets. The evaluation metrics include classification accuracy on the test data, training time, and test time\footnote{By test time, we mean the inference time of the trained/pruned network over the test data.}. 

For LITE-CNN, we further report the \textit{pruning rate}, which quantifies the percentage of nodes retained relative to the total number of nodes in the original conventional network during the pruning process. This pruning rate is computed as follows
\begin{align}\label{eq:pruning rate}
    R_p  = 1 - \frac{\sum_{l=1}^{L}{\tilde{m}}_l}{\sum_{l=1}^{L}{d_l}},
\end{align}
where $\tilde{m}_l$ denotes the number of randomly weighted nodes retained by LITE in the $l$-th layer.

According to the comparison in Table \ref{tab:lite-cnn comparison}, the mean test accuracies of LITE-CNN for MNIST, Fashion-MNIST, and CIFAR100 are slightly higher than those of Conventional CNN. For CIFAR10, the test accuracy of LITE-CNN is slightly lower than that of Conventional CNN (74\% vs. 77\%). Therefore, for the majority of the datasets used, we can claim that LITE-CNN preserves the test accuracy.

In terms of training time, however, LITE-CNN is at least 4 times faster than Conventional CNN, and in terms of inference time, LITE-CNN is at least 3 times faster than Conventional CNN. The improvement in training time achieved by LITE-CNN is because, during the training process, LITE-CNN does not use SGD and backpropagation to train the entire network. Instead, it employs a simple linear classification to prune the hidden layers and perform label prediction at the final layer. The improvement in test time is due to the pruning of redundant node features.

According to Table \ref{tab:lite-cnn comparison}, the pruning rates of LITE-CNN, computed according to \eqref{eq:pruning rate}, range from 46\% to 80\%, with a mean pruning rate of approximately 60\% across the four datasets. We note that the pruning rate achieved is significantly higher than the best sparsity level considered in \cite{ramanujan2020s}, which was set to 50\%. 

It is important to note that, unlike conventional weight pruning methods, which preserve the network architecture while sparsifying its parameters, the proposed approach removes randomly weighted nodes, thereby achieving substantially greater reductions in computational cost.

\begin{figure}[!t]
	\centering
	% First subfigure
	\subfloat[]{\includegraphics[width=0.7\columnwidth]{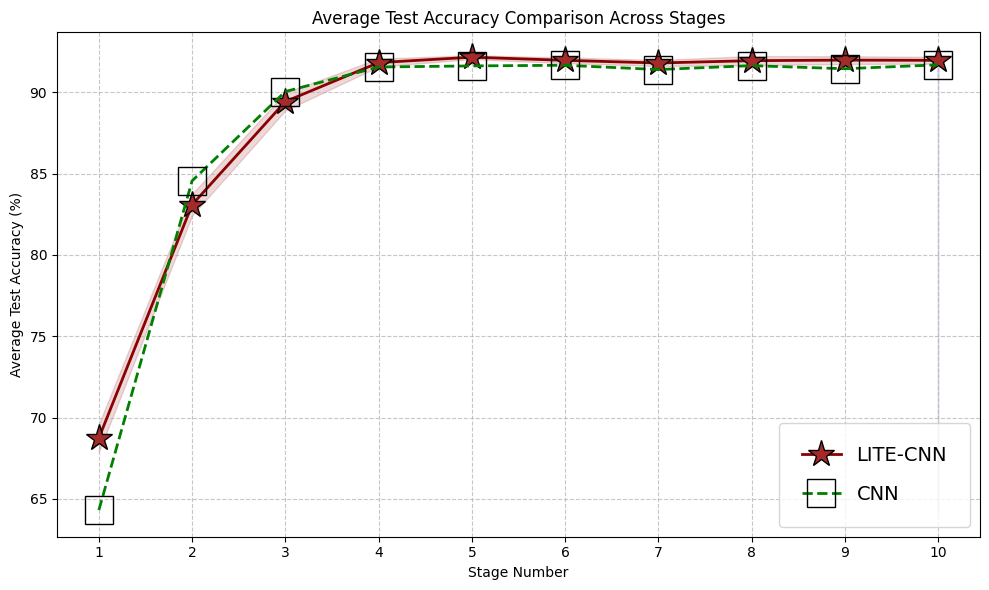}%
		\label{fig:lite-cnn-fshn-mnst-acc-300-10}}
	\vfil
	% Second subfigure
	\subfloat[]{\includegraphics[width=0.7\columnwidth]{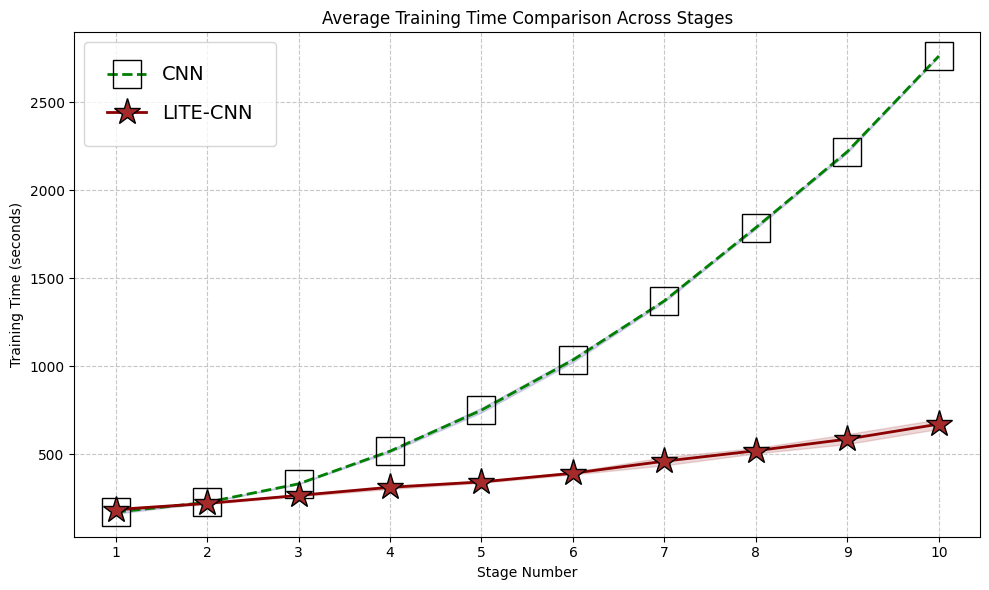}%
		\label{fig:lite-cnn-fshn-mnst-train-time-300-10}}
    \vfil
	% Third subfigure
	\subfloat[]{\includegraphics[width=0.7\columnwidth]{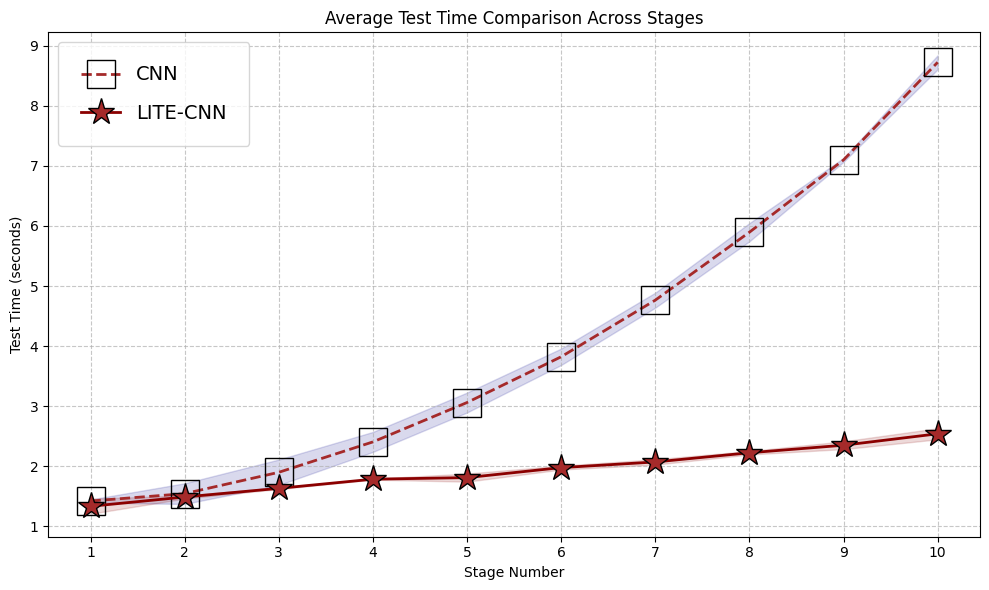}%
		\label{fig:lite-cnn-fshn-mnst-test-time-300-10}}
	\caption{Comparison of the performance of LITE-CNN with conventional training of the unpruned CNN (with $L=10$ layers and $d = 300$ nodes) on the Fashion-MNIST dataset based on (a) test accuracy (\%), (b) training time (s), and (c) test time (s).}
	\label{fig:comp-fshn-mnist-300-10}
\end{figure}

For a more detailed analysis, in Fig. \ref{fig:comp-fshn-mnist-300-10}, we compare the performance of LITE-CNN and Conventional CNN on the Fashion-MNIST dataset by incrementally adding hidden layers up to 10. As shown in Fig. \ref{fig:comp-fshn-mnist-300-10}(a), in the first hidden layer, the test accuracy of LITE-CNN is 4\% higher than that of the Conventional CNN. As additional hidden layers are added, the test accuracy of LITE-CNN remains approximately comparable to that of the Conventional CNN. Figure \ref{fig:comp-fshn-mnist-300-10}(b) shows that the training time of LITE-CNN is substantially lower than that of the Conventional CNN, particularly as the number of hidden layers approaches 10. Similarly, Fig. \ref{fig:comp-fshn-mnist-300-10}(c) shows that the test time of LITE-CNN becomes substantially lower than that of the Conventional CNN, as the depth of the network increases.

\begin{figure}
    \centering
    \includegraphics[width=0.7\linewidth]{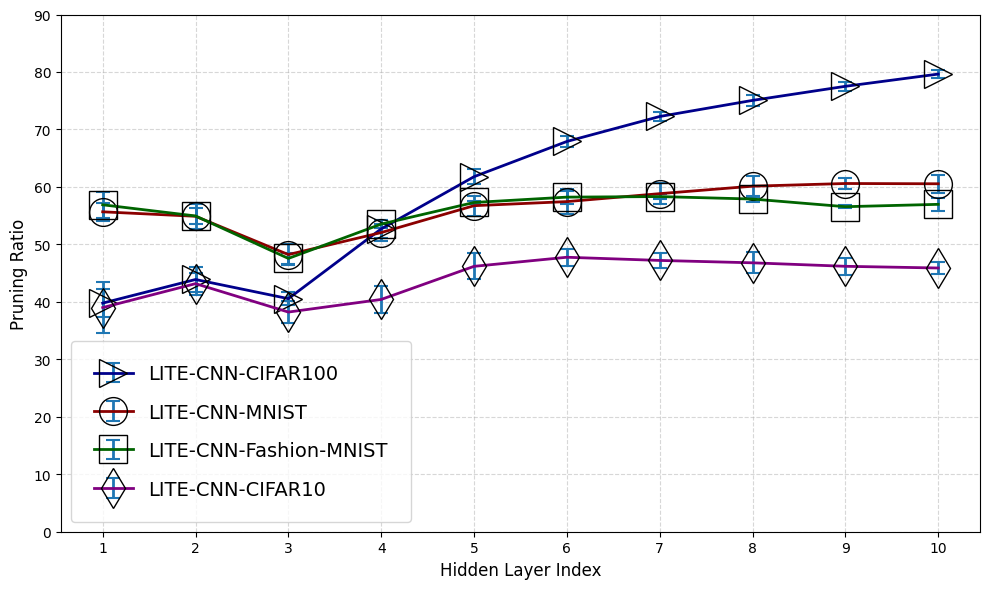}
    \caption{Pruning Ratios of node features by LITE-CNN across MNIST, Fashion-MNIST, CIFAR10, CIFAR100 datasets.}
    \label{fig:all_pruning ratios}
\end{figure}

In Fig. \ref{fig:all_pruning ratios}, we also plot the pruning ratios for LITE-CNN with different numbers of hidden layers over four publicly available datasets. In general, the trend of the node pruning rates is increasing. The minimum node pruning rate in the 10th layer is 45\% for CIFAR10, and the maximum pruning rate in the 10th layer is 80\% for CIFAR100. For MNIST and Fashion-MNIST, the node pruning rate reaches around 60\%. 

% To better understand the reduction in computational complexity achieved by LITE, we also compute the pruning rate of the randomly weighted nodes as follows.
% \begin{align}\label{eq:node pruning rate}
%     R_p^{(2)} := 1 - \frac{\sum_{l=1}^{L}{\tilde{m}}_l}{\sum_{l=1}^{L}{d_l}},
% \end{align}

% In Fig. \ref{fig:all_pruning ratios_2}, we compute the node pruning rate according to \eqref{eq:node pruning rate}. This demonstrates that, as depth increases, a large portion of the remaining node features are merely copies of the outputs from preceding layers, which have no significant impact on the computational complexity of LITE-CNN. However, most of the randomly weighted nodes are pruned, as demonstrated in Fig. \ref{fig:all_pruning ratios_2}, resulting in a significant decrease in the inference time of the final model.

\begin{table*}
\centering
\caption{Comparison of the performance of LITE-FCN with Conventional FCN. The number of layers and the number of nodes are $L=1$ and $d_1 = 10^5$, respectively.}
\label{tab:lite-fcn comparison}
\vspace{6pt}
\renewcommand{\arraystretch}{1.25}
\begin{tabular}{!{\vrule width 0.7pt}c!{\vrule width 0.7pt}c!{\vrule width 0.7pt}c!{\vrule width 0.7pt}c!{\vrule width 0.7pt}c!{\vrule width 0.7pt}c!{\vrule width 0.7pt}}
\Xhline{0.7pt}
\textbf{Method} & \textbf{Metric} & \textbf{MNIST} & \textbf{Fashion-MNIST} & \textbf{CIFAR10} & \textbf{CIFAR100} \\ \Xhline{0.7pt}
 \multirow{4}{*}{\textbf{LITE-FCN}} 
 & Accuracy (\%) & $\mathbf{98.26} \pm 0.05$ & $\mathbf{89.65} \pm 0.18$ & $50.53 \pm 0.47$ & $13.72 \pm 0.7$ \\ \cline{2-6} 
  & Pruning Rate (\%) & $82.81 \pm 0.87$ & $82.49 \pm 0.62$ & $82.63 \pm 0.58$ & $95.44 \pm 0.07$\\ \cline{2-6} 
  & Training Time (s) & $\mathbf{171.7} \pm 6.87$ & $\mathbf{171.36} \pm 5.05$ & $\mathbf{205.85} \pm 4.96$ & $\mathbf{219.13} \pm 4.96$\\ \cline{2-6}
  & Test Time (s) & $\mathbf{1.29} \pm 0.04$ & $\mathbf{1.21} \pm 0.13$ & $\mathbf{1.62} \pm 0.06$ & $\mathbf{1.68} \pm 0.06$\\ \hline
 \multirow{3}{*}{\textbf{Conventional FCN}} 
 & Accuracy (\%) & $97.67 \pm 0.05$ & $88.82 \pm 0.64$ & $\mathbf{50.77} \pm 0.37$ & $\mathbf{23.33} \pm 0.42$ \\ \cline{2-6} 
 & Training Time (s) & $223.71 \pm 1.57$ & $217.53 \pm 6.2$ & $372.95 \pm 4.44$ & $370.35 \pm 7.07$\\ \cline{2-6}
 & Test Time (s) & $1.33 \pm 0.23$ & $1.36 \pm 0.06$ & $2.05 \pm 0.1$ & $1.97 \pm 0.13$\\ \Xhline{0.7pt}
\end{tabular}
\end{table*}
In Table \ref{tab:lite-fcn comparison}, we also apply the LITE method to FCNs and refer to the resulting method as LITE-FCN. Since the FCN architecture is not optimal for image classification tasks and its overall test accuracy is substantially lower than that of CNNs, we observe that multilayer FCNs provide performance comparable to that of single-layer FCNs. Therefore, for both the \emph{Conventional FCN} and LITE-FCN, we set $L=1$ and the initial width to $d_l =10^5$, resulting in an extremely wide network. As discussed in \cite{martinelli2026puzzling}, increasing the width of FCN layers provides escape dimensions for SGD optimization and helps prevent the optimization process from becoming trapped in poor local minima.

Across all the datasets reported in Table \ref{tab:lite-fcn comparison}, LITE-FCN achieves lower training and test times than the Conventional FCN. On average, the training time of LITE-FCN is $1.5$ times faster than the Conventional FCN. On average, the test time of LITE-FCN was 1.15 times faster than Conventional FCN. Except for CIFAR100, on which LITE-FCN achieves lower test accuracy than the Conventional FCN, LITE-FCN achieves slightly better test accuracy on the remaining datasets. Moreover, LITE-FCN prunes more than 80\% of the random nodes.

The results presented in this section demonstrate that LITE provides a significantly more computationally efficient alternative to conventional DNN training based on SGD and backpropagation.

\section{Conclusion}\label{sec:conclusion}
In this paper, we proposed LITE for identifying the most parsimonious winning ticket according to the SLTH. Instead of training a DNN with a given architecture by updating the network weights through SGD and backpropagation, LITE, following Algorithm \ref{alg:lite}, learns how to compress the randomly weighted nodes, layer by layer. Our analytical study in Theorem \ref{thm:multilayer q bound} shows that, given a sufficient amount of training data, the network architecture will be reconstructed by LITE (i.e., the winning ticket) can be made arbitrarily close to the most parsimonious winning ticket residing in a given randomly weighted DNN. Therefore, according to Corollary \ref{cor:multi cons}, LITE is a consistent algorithm for identifying the most parsimonious model. As shown in Fig. \ref{fig:intuition} and Algorithm \ref{alg:lite}, LITE simultaneously learns, in every hidden layer, how many nodes and which randomly weighted nodes should be retained. This is achieved by learning a compression function according to Definition \ref{def:q bound} that renders the node features in every hidden layer sparse, based on learning linear classification weights over the node features of each layer, then locating the knee point demonstrated in Fig. \ref{fig:cnnweightplot}, and removing the nodes whose associated linear weights lie outside the knee point. Therefore, without changing the node weights in the hidden layers, and without using SGD and backpropagation to simultaneously learn how to compress a randomly weighted DNN across all layers, LITE learns how to compress via a simple linear classification procedure. This claim is further supported by our empirical results.

According to Table \ref{tab:lite-cnn comparison}, Fig. \ref{fig:comp-fshn-mnist-300-10}, and Fig. \ref{fig:all_pruning ratios}, LITE-CNN, which is LITE applied to CNNs, on average learns to prune 60\% of the randomly weighted nodes, within training times at least 4 times faster than training a Conventional CNN, with no significant degradation in test accuracy after pruning. Moreover, the inference time of LITE-CNN is at least 3 times faster than that of the Conventional CNN. By applying LITE to FCNs, yielding LITE-FCN, we observe in Table \ref{tab:lite-fcn comparison} that, by pruning at least 80\% of the randomly weighted nodes, and with training and test times significantly lower than those of the Conventional FCNs, LITE-FCN achieves the same test accuracy as the Conventional FCN in most cases.

Based on both the theoretical and empirical results presented in this manuscript, learning to compress a DNN can serve as a complete and efficient replacement for learning to update DNN weights using SGD and backpropagation.

\appendices
\section{Proof of Theorem \ref{thm:q bound}}\label{app:thm1-proof}
	\setcounter{theorem}{0}     
    \begin{theorem}\label{thm:q bound}
	Suppose that Assumptions \ref{assm:column norm} and \ref{assm:sprs eig cond} hold, $\boldsymbol{q}_N^{(l)}$ is a compression function according to Definition \ref{def:q bound}, and $\boldsymbol{\omega}_l^*, \hat{\boldsymbol{\omega}}_l \in \mathbb{R}^{d_l}$. Then there exist universal positive constants $\bar{c}$, $c_1$, and $c_2$ such that
	\begin{align}\label{eq:q pac}
		\mathbb{P}&\!\left( \left\lVert \boldsymbol{q}_N^{(l)}\left(\hat{\boldsymbol{\omega}}_l\right) - \boldsymbol{\omega}^*_l \right\rVert_2 \le \nu_N^{(l)} \right)>
		  1 - \delta_l,
	\end{align}
where 
\begin{align}\label{eq:nu n l}
	\nu_N^{(l)} := \left(\bar{c}\frac{\alpha_c \eta^2_l}{\alpha^4} \frac{d_l\ln{d_l}}{N}\right)^{0.5} + \epsilon_N^{(l)},
\end{align}
and
\begin{align}\label{eq:delta l}
	\delta_l := c_1 e^{-c_2 \ln{d_l}}. 
\end{align}
\end{theorem}
\begin{proof}
We note that
	\begin{align}\label{eq:q omega diff}
		\left\lVert  \boldsymbol{q}_N^{(l)}(\hat{\boldsymbol{\omega}}_l) - \boldsymbol{\omega}^*_l\right\rVert_2 &= \left\lVert  \boldsymbol{q}_N^{(l)}(\hat{\boldsymbol{\omega}}_l) - \hat{\boldsymbol{\omega}}_l + \hat{\boldsymbol{\omega}}_l - \boldsymbol{\omega}^*_l\right\rVert_2 \notag\\
		&\overset{(i)}{\le} \left\lVert \boldsymbol{q}_N^{(l)}(\hat{\boldsymbol{\omega}}_l) - \hat{\boldsymbol{\omega}}_l \right\rVert_2 + \left\lVert \hat{\boldsymbol{\omega}}_l - \boldsymbol{\omega}^*_l \right\rVert_2\notag\\
		&\overset{(ii)}{\le} \epsilon_N^{(l)} + \lVert \hat{\boldsymbol{\omega}}_l - \boldsymbol{\omega}^*_l \rVert_2, 
	\end{align}
where $(i)$ follows from the triangle inequality, and $(ii)$ follows from Definition \ref{def:q bound}. 

Under Assumptions \ref{assm:column norm} and \ref{assm:sprs eig cond}, we can apply part (b) of Theorem 2 in \cite{raskutti2011minimax} to obtain the following
\begin{align}\label{eq:base bound}
	\mathbb{P}\!\left( \lVert \hat{\boldsymbol{\omega}}_l - \boldsymbol{\omega}^*_l \rVert_2 \le \left(\bar{c}\frac{\alpha_c \eta^2_l}{\alpha^4} \frac{d_l\ln{d_l}}{N}\right)^{0.5}\right) > 1 - \delta_l.
\end{align}
Adding $\epsilon_N^{(l)}$ to both parts of the predicate in \eqref{eq:base bound} yields the following
\begin{align}\label{eq:base bound eps}
	\mathbb{P}\!\left( \lVert \hat{\boldsymbol{\omega}}_l - \boldsymbol{\omega}^*_l \rVert_2 + \epsilon_N^{(l)} \le \nu_N^{(l)} \right) > 1 - \delta_l.
\end{align}
Moreover, from \eqref{eq:q omega diff} it follows that
\begin{align}\label{eq:pred comp}
	\mathbb{P}\!\left( \left\lVert  \boldsymbol{q}_N^{(l)}(\hat{\boldsymbol{\omega}}_l) - \boldsymbol{\omega}^*_l\right\rVert_2 \le \nu_N^{(l)} \right) \ge \mathbb{P}\left( \lVert \hat{\boldsymbol{\omega}}_l - \boldsymbol{\omega}^*_l \rVert_2 + \epsilon_N^{(l)} \le \nu_N^{(l)}\right).
\end{align}
Finally, combining \eqref{eq:pred comp} with \eqref{eq:base bound eps} results
\begin{align}\label{eq:q omega agg}
	&\mathbb{P}\!\left( \left\lVert \boldsymbol{q}_N^{(l)}\left(\hat{\boldsymbol{\omega}}_l\right) - \boldsymbol{\omega}^*_l \right\rVert_2 \le \nu_N^{(l)} \right) >  1 -\delta_l,
\end{align}
which is the desired result.
\end{proof}

\section{Proof of Corollary \ref{cor:q consist}}\label{app:corr1}
\setcounter{corollary}{0}     
\begin{corollary}\label{cor:q consist}
	Under the assumptions of Theorem \ref{thm:q bound}, it follows that, as $N \rightarrow \infty$, $\boldsymbol{q}_N^{(l)}(\hat{\boldsymbol{\omega}}_l)$ converges in probability to $\boldsymbol{\omega}^*_l$ in the $\ell_2$-norm. Consequently, $\mathcal{S}^{(q)}_l = \mathcal{S}^*_l$ as $N \rightarrow \infty$.
\end{corollary}
\begin{proof}
We note that as $N\rightarrow \infty$, the upper bound of $\lVert \boldsymbol{q}_N^{(l)}\!\left(\hat{\boldsymbol{\omega}}_l\right) - \boldsymbol{\omega}^*_l \rVert_2$ in \eqref{eq:q pac} converges to $0$. Moreover, from the proof of part (b) of Theorem 2 in \cite{raskutti2011minimax}, it follows that both $c_1$ and $c_2$ are linear increasing functions of $N$ (as their lower bound are linear functions of $N$). Therefore by $N\rightarrow \infty$, the probability lower bound in \eqref{eq:q pac} converges to $1$. As a result, for $N\rightarrow \infty$, $\mathcal{S}^{(q)}_l = \mathcal{S}^*_l$ holds.
\end{proof}

\section{Proof of Theorem \ref{thm:multilayer q bound}}\label{app:thm2}
\begin{theorem}\label{thm:multilayer q bound}
	Suppose Assumptions \ref{assm:column norm} and \ref{assm:sprs eig cond} hold, and $\boldsymbol{q}_N^{(l)}(\hat{\boldsymbol{\omega}}_l)$, $l\in [L]$, is a compression function according to Definition \ref{def:q bound}.
	Let us define the predicates $\mathsf{F}_l$, $l\in [L]$, as follows
	\begin{equation}\label{eq:al}
		\mathsf{F}_l := \left(\left\lVert \boldsymbol{q}^{(l)}_N\!\left(\hat{\boldsymbol{\omega}}_l\right) - \boldsymbol{\omega}^*_l \right\rVert_2 \le \nu_N^{(l)} \right),
	\end{equation}
where $\nu_N^{(l)}$ is defined as \eqref{eq:nu n l}. Then, it follows that
	\begin{equation}\label{eq:Fl L}
		\mathbb{P}\left(\bigwedge_{l=1}^L \mathsf{F}_l \right)\ge 1 - \sum_{l=1}^{L} \delta_l,
	\end{equation}
where $\delta_l$ is defined in \eqref{eq:delta l}.
\end{theorem}
\begin{proof}
	We note that
	\begin{align}
		\mathbb{P}\!\left(\bigwedge_{l=1}^L \mathsf{F}_l \right) &= 1 - \mathbb{P}\!\left(\bigvee_{l=1}^L \bar{\mathsf{F}}_l \right)\notag\\
		&\overset{(i)}{\ge} 1 - \sum_{l=1}^{L} \mathbb{P}\!\left( \bar{\mathsf{F}}_l \right)\notag\\
		&\overset{(ii)}{\ge} 1 - \sum_{l=1}^{L}\delta_l,
	\end{align}
where $\bar{\mathsf{F}}_l$ is the negation of the predicate $\mathsf{F}_l$. In the above, $(i)$ follows from the union bound, and $(ii)$ follows from applying \eqref{eq:q pac} of Theorem \ref{thm:q bound}.
\end{proof}

\section{Proof of Corollary \ref{cor:multi cons}}\label{app:corr2}
\begin{corollary}\label{cor:multi cons}
	Under the assumptions of Theorem \ref{thm:multilayer q bound}, it follows that as $N\rightarrow \infty$, $\mathbb{P}\!\left(\bigwedge_{l=1}^L \mathsf{F}_l \right) \rightarrow 1$. Equivalently, for $N\rightarrow \infty$, $\mathbb{P}\!\left(\bigwedge_{l=1}^L \left\{\mathcal{S}^{(q)}_l = \mathcal{S}^*_l\right\}\right) \rightarrow 1$.
\end{corollary}
\begin{proof}
	From the definition of $\delta_l$ in \eqref{eq:delta l} and the discussion in the proof of Corollary \ref{cor:q consist}, it follows that $\delta_l \rightarrow 0$ as $N \rightarrow \infty$, which implies that $\mathbb{P}\!\left(\bigwedge_{l=1}^L \mathsf{F}_l \right) \rightarrow 1$. Then it immediately follows that as $N \rightarrow \infty$, $\mathbb{P}\!\left(\bigwedge_{l=1}^L \left\{\mathcal{S}^{(q)}_l = \mathcal{S}^*_l\right\}\right) \rightarrow 1$ holds.
\end{proof}

\bibliographystyle{IEEEtran}
\bibliography{bibtex/vswrm_bib}

\end{document}